\documentclass[conference]{IEEEtran} 
\usepackage{graphicx} 
\usepackage{amsmath}  
\usepackage{cite}     
\usepackage{url}      

\usepackage[utf8]{inputenc}
\usepackage[margin=1in]{geometry}
\usepackage{booktabs}    
\usepackage{pifont}      
\usepackage{xcolor}      
\usepackage{array}       
\usepackage{colortbl}    
\usepackage{caption}     

\definecolor{lightgrey}{RGB}{245, 245, 245}
\definecolor{checkgreen}{RGB}{34, 139, 34}
\definecolor{crossred}{RGB}{178, 34, 34}

\newcommand{\cmark}{\textcolor{checkgreen}{\ding{51}}~Yes}
\newcommand{\xmark}{\textcolor{crossred}{\ding{55}}~No}

\newcommand{\revision}[1]{#1}

\usepackage{amsthm}
\newtheorem{ruleenv}{Rule}

\title{\revision{AISS: An Ontology for Aircraft Turnaround Operations and Event Confirmation}}

\author{
\IEEEauthorblockN{
Aiman Al Masoud\IEEEauthorrefmark{1},
Marco Arazzi\IEEEauthorrefmark{1}\IEEEauthorrefmark{4},
Davide Gabrielli\IEEEauthorrefmark{2},
Antonino Nocera\IEEEauthorrefmark{1},
Matteo Zucchetti\IEEEauthorrefmark{3}
}

\IEEEauthorblockA{\IEEEauthorrefmark{1}
Department of Electrical, Computer and Biomedical Engineering, University of Pavia, Pavia, Italy\\
Emails: \{aiman.almasoud01, marco.arazzi01\}@universitadipavia.it,
antonino.nocera@unipv.it
}

\IEEEauthorblockA{\IEEEauthorrefmark{2}
Operational Innovation Unit, SACBO SpA, Grassobbio (BG), Italy\\
Email: dgabrielli@sacbo.it
}

\IEEEauthorblockA{\IEEEauthorrefmark{3}
Process Engineering Unit, SACBO SpA, Grassobbio (BG), Italy\\
Email: mzucchetti@sacbo.it
}

\IEEEauthorblockA{\IEEEauthorrefmark{4}
Corresponding author: marco.arazzi01@universitadipavia.it
}
}

\begin{document}

\maketitle  

\begin{abstract}
\revision{During aircraft turnaround, airport partners need to know which operations can proceed, which resources they require, and what evidence confirms that their prerequisites have been met. We present the Airport Information Semantic Scheme (AISS), an OWL ontology that represents ground operations, their dependencies and resource requirements, and the sources that report events. Five competency queries returned the expected answers for a synthetic turnaround scenario. A separate comparison across ten synthetic cases showed how source qualification and sensor independence affected readiness decisions. Accepting a report from a qualified operator or corroboration from two independent sensors yielded one false readiness decision, compared with five when any positive report was accepted. A resource allocation simulation illustrates how two planners can use the same event and resource descriptions. The evaluation establishes these capabilities for the modelled scenarios. Future work will investigate whether AISS can improve information retrieval and support access control in a shared airport information system.}
\end{abstract}

\section{Introduction}

Modern airport operations are complex ecosystems involving the coordination of multiple systems, stakeholders, and workflows. From aircraft ground handling and passenger processing to baggage management and flight scheduling, each subsystem generates vast amounts of structured and unstructured data. Ensuring seamless communication, collaborative decision-making, and situational awareness across these domains remains a key challenge, especially as digital transformation continues to reshape the aviation industry.

Traditional data systems, while effective in isolated contexts, often fall short in representing the dynamic, heterogeneous, and context-rich nature of information in airport environments. The lack of a unified information model can result in fragmented systems, data silos, and lack of interoperability between stakeholders such as air traffic controllers, airport authorities, ground service providers, and airline operators.

Semantic technologies, and ontologies in particular, offer a powerful solution to address these challenges. An ontology provides a formal, machine-readable representation of domain knowledge, capturing key entities, their properties, and the relationships between them. In the context of airports, an ontology enables the consistent modeling of diverse concepts such as terminals, gates, aircraft, personnel roles, and operational states. This semantic layer supports the integration of heterogeneous datasets and fosters interoperability between systems, enabling enhanced decision support, automation, and scalability.

In this paper, we present AISS (Airport Information Semantic Scheme), an ontology for the airport domain focused on modelling and optimizing ground operations, and in particular: aircraft turnaround.

We developed AISS in the context of ACDM (Airport Collaborative Decision Making)~\cite{acdm} which is the process by which the actors across several airports co-ordinate by sharing real-time information. As such, the general goal of AISS is to facilitate communication between the various stakeholders involved in the airport ecosystem.

In particular, AISS focuses on optimizing the turnaround process, which includes all ground operations that take place from the moment an aircraft touches down and is parked at a stand on the apron, to the moment the aircraft takes off for its next flight.

An aircraft's turnaround is the short window of time during which various critical operations have to be performed, such as: (dis-)embarking passengers, refuelling, re-stocking, maintaining, and sanitizing the aircraft.

Optimizing turnaround means ensuring that all of these operations are performed safely and efficiently, minimizing the time needed to get the aircraft ready for its next departure, by optimally allocating the finite resources of an airport (e.g. apron space, taxiways, runways, personnel ...).

\revision{AISS connects two questions that arise during aircraft turnaround: what must happen before an operation can start, and what evidence supports the conclusion that its prerequisites have been met? We make three contributions.}

\begin{itemize}
    \item \revision{An OWL model that extends SemIoE with turnaround events and their temporal dependencies, required participants, and locations.}
    \item \revision{A representation of event detection sources that distinguishes the agents or sensors reporting a turnaround event from the people or equipment participating in it.}
    \item \revision{Two demonstrations of the model. A resource-allocation simulation uses event and resource descriptions, and a rule-based example illustrates how reports from different sources affect whether a downstream operation is inferred to be ready under an illustrative confirmation policy.}
\end{itemize}

We will begin by a high-level description of the airport domain, and we will briefly review the existing scientific literature and related work, highlighting what we think are the current limitations that our work will address.

We will then proceed to further specify our reference scenario and assumptions, delimiting the scope of our ontology and the intended use cases, and setting some non-functional requirements.

We will then succinctly describe the methodology that we used to construct the ontology.

We will hence proceed to give a high-level overview of the ontology, its main classes, properties, and general structure.

We will then touch upon the evaluation that we conducted on our ontology to assess its adequacy, and we will conclude with some general remarks on its limitations and what we plan to do in future work.
Ontology available at: \url{https://dcalab-unipv.github.io/aiss/}.

\section{Background and Related Work}

\subsection{Domain Description}

A modern airport is a highly heterogeneous environment; it includes several kinds of physical entities such as: Ground Support Equipment (GSE), sensors (such as cameras), actuators, smart devices such as AVDGS (Advanced Visual Docking Guidance System), and of course: aircraft.

A holistic view of the domain must also take into account exogenous entities such as Foreign Object Debris (FOD), which can present critical safety challenges if left unchecked.

All of these physical objects occupy spatial locations at any given time. Spatial locations include the apron, which is the paved area where aircraft park, are (un-)loaded, refueled, boarded, and undergo maintenance.

The apron is typically sub-divided into several stands for individual aircraft to occupy; each stand may be connected to some gate for the passengers to reach the aircraft. The taxiways are the special stretches of road that aircraft use to locomote while on the ground, and the runways are used by the aircraft to take off and land.

Several kinds of personnel operate daily on airport permises: ground crew, cabin crew, and flight crew operators to name a few broad categories. Naturally, passengers are also part of the equation.

Various organizations operate simultaneously on airport grounds, motivating the need for an adequate and seamless exchange of information between the parties. The airport manager, control tower, airline operators, and the various handlers such as the fuel supplier, caterer and cleaning service operator, and so on, all need to be able to share information effectively.

Events are another kind of important albeit non-physical entity that figures prominently in the airport domain. Ground operations are undoubtedly temporal processes, comprising of discrete stages that can depend on each other. For instance, an airplane can leave the stand it is parked in only if it has passed all of the routine checks, and has received a formal approval from the airport manager.

\subsection{Related work}

A general overview of the use of ontologies in the aviation sector is offered in \cite{7777971}; this work outlines the benefits of the semantic approach applied to the aerospace domain, including terminology standardization and the capability to act as a lingua franca between stakeholders that speak very different languages (i.e. integrate of information from multiple sources). This need for integration across heterogeneous sources and stakeholders is also central to IoE-based frameworks for human-centric Industry, where a shared semantic layer connects devices, systems, and people~\cite{arazzi2025ioe}.

The paper also highlights how ontologies, just like traditional relational databases, allow querying data, but on top of that also allow querying metadata (due to their reflexive nature), and can declare axioms and meta-properties that enable data inference through dedicated reasoning engines. The possibility of reasoning over an ontology can be useful for decision support systems, such as the scheduling and communication systems of an airport. Semantics also support runtime monitoring, semantic data stream analysis has been used to secure IoE environments by detecting anomalous behavior in device data streams~\cite{arazzi2025securing}, a capability that is relevant to the sensor-rich airport setting. Ontolgies can also provide the underlying schema to perform information extraction from unstructured text. In the opposite direction, knowledge graphs can be queried through LLMs, as in~\cite{arazzi2025augmented}, which augments knowledge graph querying with LLMs and lowers the barrier to accessing ontology-based data without writing formal queries.

The NASA Air Traffic Management Ontology (ATM) \cite{keller2017nasa} is a general purpose ontology pertaining to the US National Airspace System (NAS), and includes classes corresponding to flights, aircraft, manufacturers, airports, airlines, air routes, air traffic control advisories, weather phenomena, and others. The NASA ATM ontology broadly models the aerospace domain, and does not focus specifically on the airport domain.

The ICARUS ontology \cite{icarus} integrates and extends the ATM ontology, and is designed to be easily integrated with other domains. The authors showcase a few examples of cross-domain integration, such as: integrating ICARUS with epidemiological ontologies to detect patterns in how disease are spread by passengers during flights. ICARUS can also integrate with social media data to predict sentiment towards a flight. In addition to that, when ICARUS is integrated with passenger data, it can be used to power recommendation systems, with SPARQL~\cite{seaborne2008sparql} funcitoning as query language for information retrieval. A complementary approach to SPARQL-based retrieval is RAG-IoE~\cite{arazzi2025rag}, which combines LLMs with IoT context-aware information retrieval in Industry 5.0 settings.

In~\cite{vennesland2019matching}, an attempt is made at aligning the NASA ATM ontology with the more widely used European AIRM (ATM Information Reference Model) ontology framework~\cite{airmo}, pinpointing semantic mismatches between US and European aviation regulatory metadata. The AIRM ontology also constitutes the semantic layer of the SWIM~\cite{fernandez2014swim} technical interoperability framework, enabling a common understanding of the information exchanged through SWIM services.

The AIRCRAFT ontology~\cite{ast2014creating} focuses on generic single aisle civil transport aircraft. AIRCRAFT semantically models airplane components, with the aim of facilitating information exchange between the manufactures of the different parts.

Although not associated with scholarly publication, the Airfield Ontology project~\cite{AirfieldOntology}, created by researchers at the University of Cairo and published on GitHub, provided us with a useful point of reference for identifying foundational airport entities and relationships in the initial phases of our research. The ontology offers a lightweight schema that captures basic airport elements such as runways, taxiways, aprons, and other airside facilities.

A few recent works have employed natural language processing to analyze unstructured aviation safety reports, \cite{ison2026} has tracked the narrative shift across the years in how aviation accidents are described by investigators, while~\cite{electronics13193936} constructs an ontology for aviation accident causation, using it to build a knowledge graph from aviation accident reports. Prompt engineering and LLM-as-a-Judge techniques are employed for automatic information extraction.

The authors of~\cite{kabashkin2025ontology} present an ontology-driven digital twin framework to support decision systems in the aviation maitenance operations domain.

EMILI-SITE~\cite{10.1145/2063518.2063540} is an example of decision support system for contingency planning in airports, specifically: to manage fire emergencies. It is based on a custom ontology tailored to model the Nikola Tesla Aiport in Belgrade, and uses an inference engine to assess the gravity of the fire and to dynamically find the fastest and safest evacuation route, informed by live data coming from a SCADA (Supervisory Control and Data Acquisition) system.

In~\cite{10239939}, the authors present a real-time method to represent airport state as semantic ``scene" objects, relying on airport BIM (Building Information Model) and on a custom ontology of airport ground operations. This strategy enables 3D visualization of the scenes, and low-cost monistoring, with the goal of improving operational efficiency and supporting airport personnel during ground operations.

In~\cite{10415285}, the authors employ a semantic model to inform a planning solution for efficient taxiway operations with hard and soft constraints, designed to handle unexpected events an modify its plan accordingly in real-time; suggesting that a similar semantic approach could be applied more in general to the scheduling of turnaround operations.

\subsubsection{Limitations of prior work}



\begin{table}[htbp]
\centering
\caption{\textbf{Ontology Layers Coverage Matrix}}
\label{tab:ontologyComparison}
\small
\renewcommand{\arraystretch}{1.2}

\resizebox{0.5\textwidth}{!}{%
\begin{tabular}{lccccccc}
\toprule
\textbf{Ontology} &
\textbf{1} &
\textbf{2} &
\textbf{3} &
\textbf{4} &
\textbf{5} &
\textbf{6} &
\textbf{7} \\
\midrule
AirfieldOnt \cite{AirfieldOntology}
& \cmark & \cmark & \xmark & \xmark & \xmark & \xmark & \xmark \\
\rowcolor{lightgrey}
AISS
& \cmark & \cmark & \cmark & \cmark & \cmark & \xmark & \cmark \\
SceneGen \cite{10239939}
& \cmark & \cmark & \cmark & \cmark & \xmark & \xmark & \xmark \\
\rowcolor{lightgrey}
MultiDomain \cite{10415285}
& \cmark & \cmark & \cmark & \xmark & \xmark & \cmark & \xmark \\
\bottomrule
\end{tabular}%
}

\vspace{0.3em}
\scriptsize
\begin{tabular}{ll}
1 & Physical Airport Infrastructure \\
2 & Aircraft \& Logistics \\
3 & Operational Processes \& Turnaround \\
4 & GSE \& Human Resources \\
5 & Organizational Governance \& Access \\
6 & Physical Context Layer \\
7 & Event Tracing Layer \\
\end{tabular}

\end{table}

Table \ref{tab:ontologyComparison} provides a layerwise summarized comparison of this work (AISS) to three of the most relevant existing surveyed ontologies. We note that we were not able to access the full formal ontology specifications for two of these surveyed works (\cite{10415285}, \cite{10239939}) so we are relying entirely on the descriptions provided in the respective papers.

Overall, AISS provides broad coverage for most of the layers included in the other ontologies, while adding the Organizational Governance Layer (by referencing \cite{semioe} and \cite{OrgOntology}), and providing extensive coverage of the GSE \& Human Resources Layer, which is important for turnaround operations.

AISS does not attempt to precisely model lower-level physical details such as geometric and spatio-temporal properties of aircraft, so it lacks a Physical Context Layer, present only in~\cite{10415285}.

Compared to existing work, AISS also reifies events, making events first class citizens alongside physical objects, and allowing the ontology to specify dependency relations directly between events of different kinds. 

This also enables the tracking of event detection sources (i.e. agents and sensors), which is a key feature of AISS, and is explored more in detail in section~\ref{sec:evtSourceTracking}.

\section{Reference Scenario}

\subsection{Scope}

AISS is an airport ontology that models an airport's ground operations, focusing on turnaround operations in particular, and as such it models entities and events that happen on the airport's grounds. AISS models an airplane flight without modelling aircraft routes, meteorological conditions, or other aspects that pertain to navigation while in the air; although it can be forseeably integrated/extended with the relevant ontologies.

\subsection{Competency Questions}

\revision{We use competency questions (CQs) to specify what AISS and the associated confirmation policy should answer about a disembarkation scenario.}

\begin{itemize}
    \item \revision{CQ1. Which prerequisite event is explicitly recorded for this disembarkation?}
    \item \revision{CQ2. Which available pieces of equipment at the stand satisfy the bus and stair truck requirements?}
    \item \revision{CQ3. Which sources detected the stair truck approach?}
    \item \revision{CQ4. Which completed stair truck approach belongs to the current turnaround?}
    \item \revision{CQ5. Which of two confirmation policies accepts the same pair of independent camera reports?}
\end{itemize}

\subsection{Non-functional Requirements}

Safety-critical operations in modern airports are subject to stringent safety \& security constraints, some of which are periodically re-assessed through a continuous risk-assessment process that involves various stakeholders. 

This imposes on AISS a requirement for easy extensibility and maintainability. AISS must provide a common core of relatively general concepts, that can be easily extended to create more specific concepts.

AISS must also provide a mechanism that allows to trace airport events to their detectors (e.g. agents, cameras), to allow for easily maintainable event-occurrence confidence rules, this is explained more in depth in Section~\ref{sec:evtSourceTracking}. 

\section{Ontology Design Methodology}

\subsection{Knowledge acquisition process}

As in the SemIoE ontology, we design AISS with the principles Linked Open Terms (LOT) \cite{POVEDAVILLALON2022104755} in mind. LOT is an industrial methodology for developing ontologies that emphasizes a structured and iterative workflow where requirements are defined and discussed with the help of domain experts, and where existing ontologies are re-used as much as possible.

To create our ontology, we read the informative material prepared by the experts of the domain, analyzing it to identify the important entities and infer the most convenient abstractions. The ontology was iteratively refined by critical re-examination and discussion with domain experts.

\subsection{Reuse and alignment with existing ontologies}

AISS is formalized using RDF~\cite{world2014rdf} and OWL~\cite{owl2overview2012}, and it extends the following existing ontologies: SemIoE, BOT, FOAF and ORG.

SemIoE (namespace: ioe)~\cite{semioe} is a lightweight ontology for the domain of IoE (Internet of Everything) designed for use in the context of Industry 5.0, to facilitate collaboration between heterogeneous actors in an industrial ecosystem, favoring a user-centric approach. AISS extends SemIoE to benefit from its collaboration and delegation mechanism that allows agents in a workplace to seamlessly share resources based on their roles.

BOT (namespace: bot)~\cite{rasmussen2020bot} is the Building Topology Ontology, and it defines sites (i.e. spatial locations) and their basic properties such as containment and adjacency. AISS extends it to benefit from its topology axioms when defining the spatial locations of an airport. 

ORG (namespace: org) is the Organization ontology~\cite{OrgOntology}, and it defines useful classes and properties that relate to organizatons. It is relevant to our domain due to the presence of several organizations (and sub-organizations) operating on airport grounds.

FOAF (namespace: foaf)~\cite{foaf} is the Friend Of A Friend ontology, it defines useful properties of people and social networks, and it defines some basic properties of agents.

\section{Ontology Overview}

\begin{figure*}[t]
    \centering
    \includegraphics[width=0.88\textwidth]{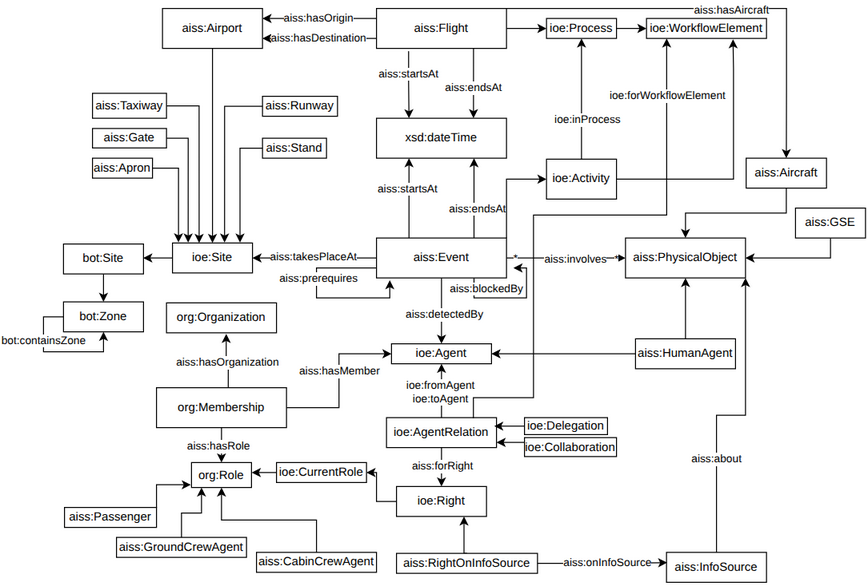}
    \caption{\revision{Core AISS classes and relationships. An event links to its location, its participants, and the agents that detect it. It can also depend on other events. Unlabelled arrows denote subclass relationships.}}
    \label{fig:ontologyOverview}
\end{figure*}

\revision{Figure~\ref{fig:ontologyOverview} places the event model alongside airport locations, equipment, and organizational roles.}

\subsection{Event}

The central class of the AISS ontology is the Event, which specializes into all of the various ground operations through subclassing.

For an overview of event-based ontology models, refer to~\cite{ali2022representation}; out of the four elements of an event identified in the survey (patial extent, temporal extent, participant, and sub-event) we implement the first three, as we shall discuss.

We model an Event as having a starting time and an ending time. An event takes place at exactly one site on the airport grounds; we specify the kind of site an Event subclass should take place at using a type restriction on the aiss:takesPlaceAt property.

An Event can involve (aiss:involves) one or more physical objects (which include aircraft, GSEs, as well as human agents and smart objects). The objects that are involved in an Event are understood as playing an essential or important role therein, such as being resources that have to be deployed to perform an action. For instance: during a ``Check Parking Event" a ``Ramp Agent'' should be dispatched to check the Stand (i.e. the place where an aircraft will park) for Foreign Object Debris.

\revision{Qualified cardinality restrictions specify the minimum number of participants of a given type. For example, the following axioms from AISS are shown in Manchester syntax. The disembarkation class inherits both equipment requirements from its parent class.}

{\small\ttfamily\raggedright\color{black}
Event SubClassOf takesPlaceAt exactly 1\par
StairsPassengerTransferEvent SubClassOf\par
\hspace*{1em}involves min 1 Bus,\par
\hspace*{1em}involves min 1 StairTruck\par
GSEApproachEvent SubClassOf\par
\hspace*{1em}prerequires some MainLandingGearBlockEvent\par
}

\revision{Under OWL's open-world semantics, a disembarkation record without an explicit bus link can still be consistent. The cardinality axiom implies that a bus exists without identifying a bus in the data. A planner therefore needs an explicit record of an available bus before it can allocate one.}

For logging and traceability purposes, we also allow an Event to be related to the agent(s) that detected it, and may or may not be actually involved therein; for instance: an AVDGS may detect an ``Aircraft Parking Event". This epistemological information can help diagnose problems with sensors and other IoT equipment, and allows to define the level of redundancy for the detection of events, as better explain in Section~\ref{sec:evtSourceTracking}.

\revision{The property \texttt{prerequires} expresses a start dependency. In the intended execution semantics, each applicable prerequisite must finish before the dependent event may start. The property \texttt{blockedBy} expresses a finish dependency. The dependent event can remain active while the blocking event runs, but it can finish only after that blocker has ended. The OWL existential restriction above describes a required kind of prerequisite. An application must identify the applicable event instances and check their completion and timing.}

To benefit from the useful properties defined in SemIoE, we let our Event class extend SemIoE's ioe:Activity class; defining our aiss:involves property as the inverse of ioe:engagedIn.

\subsection{Site}

The topology of an airport and its constituent premises is modelled as sites (ioe:Site) which themselves extend bot:Site. The airport itself is modelled as a site. A site can contain other sites (bot:containsZone) or be reachable from another site (bot:adjacentZone). 

An airport contains at least an apron, a taxiway, a runway and a gate. An apron contains at least a stand (typically many) and a fuel safety zone. A stand is connected to at least one gate.

\subsection{Organization}

Agents can be part of broader organizations. Following the ORG ontology, we model an agent's membership as a reified class that connects an agent, an organization and a role (i.e. the role played by the agent in that organization). This has the benefit of allowing a many-to-many relationship between agents, organizations and roles; while enforcing the notion that any member of an organization must have an explicit role therein.

To represent the various roles that airport staff can play in an airport's ecosystem (e.g. FuelSafetySupervisor, ControlTowerOperator, RampAgent...), we subclass org:Role, rather than subclassing the aiss:HumanAgent class. This decouples the functional role played by an agent from the agent's ``implementation", foreseeing a greater deployment of semi-automated HITL (Human In The Loop) systems alongside traditional fully manual roles.

\subsection{Flight}

The Flight class is modelled as having a start time, an end time, an origin airport, a destination airport, an aircraft, and of course one or more passengers and deadload. We let aiss:Flight extend ioe:Process, since we conceptualize it as being longer in duration than an aiss:Event or ioe:Activity.

\subsection{GSE}

We model the various Ground Support Equipment (GSEs) as physical objects that can partake in Events. Examples of GSEs include: PushbackTractor, StairTruck, Bus, Ambulift, and so on.

\subsection{InfoSource}

SemIoE introduces the idea of agents having rights over environments or smart objects, based on their own role in an organization, and on their active collaborations with other agents.

We extend this concept to encompass rights that an agent can have on an information source. We think of an information source as an API endpoint that can be queried to obtain information about some resource (physical object) in the ecosystem.

We extend the concept of ``right'' with a RightOnInfoSource class that grants a right to access an information source.

\section{Validation}

\subsection{\revision{Competency Question Evaluation}}

\revision{We evaluated CQ1--CQ5 by running SPARQL 1.1 queries with RDFLib on the published AISS graph and a synthetic turnaround snapshot. The snapshot supplies equipment availability, turnaround identifiers, and the inputs to the confirmation policy. CQ2 follows the subclass hierarchy to read the equipment requirements inherited by the disembarkation class. CQ4 uses asserted completion statuses and two candidate approaches for the same aircraft, equipment, and stand in different turnarounds. CQ5 evaluates two policy variants on the same reports in SPARQL.}

\begin{table}[htbp]
\centering
\caption{\revision{Competency question results on the synthetic turnaround snapshot.}}
\label{tab:cqResults}
\small
\color{black}
\begin{tabular}{@{}lp{0.36\columnwidth}p{0.42\columnwidth}@{}}
\toprule
\textbf{CQ} & \textbf{Query basis} & \textbf{Expected and observed} \\
\midrule
CQ1 & Recorded prerequisite link & Main landing gear blocking event \\
CQ2 & Inherited equipment types and availability at the stand & Available bus and stair truck. Busy truck and tractor excluded. \\
CQ3 & Detection links & Both cameras \\
CQ4 & Completion status and turnaround match & Only the current approach \\
CQ5 & Qualified operator or two independent sensors versus qualified operator only & Only the policy that accepts two independent sensors \\
\bottomrule
\end{tabular}
\end{table}

\revision{All five queries returned the expected answers (Table~\ref{tab:cqResults}). These results cover the specified cases on a synthetic snapshot. Class satisfiability and SWRL entailment require separate reasoner checks.}

\subsection{Dynamic Planning Simulation}

\revision{The OWL axioms describe required participant types and dependencies. The confirmation rules in Section~\ref{sec:evtSourceTracking} derive event statuses from the evidence in a particular snapshot. The simulator maintains resource availability in the world model and applies allocation and event-transition rules as simulated time advances. For a shared resource such as a stair truck, the planner checks availability against current assignments before dispatching it. Assignment and travel time are therefore evaluated against the current world state.}

The AISS ontology describes the events (i.e. tasks) that take place during turnaround and the interdependencies between them, specifying the resources that each task requires.

Because of this, AISS can be used to drive simulations of dynamic planning in airport turnaround.

For these experiments, we limit ourselves to the subset of the ontology that describes the events and required resources.

The simulation includes a dynamic scheduler (or ``planner") that allocates resources to events taking place during turnaround. The goal of running the simulation is to test the performance of the scheduler(s) under different circumstances, for instance: under the influx of an unpredictable environment causing delays in the active events.

We stipulate that the only kind of action that the planner can perform is resource allocation: assigning resources to an event. We assume that moving a resource from one location to another, as required by the events, comes at a time-cost proportional to the distance between the source and target locations.

An event terminates once the current time of the simulation (or clock) reaches the event's ETA, and the event is neither undersupplied (i.e. lacks resources) or impeded (i.e. some other active event is blocking it). 

Furthermore, we assume that the environment can inject delays to an active event; in that case, the event's ETA is incremented by a random number of clock ticks. The environment can also randomly spawn blocking events (such as the FireEvent) which have to be solved before any other event can terminate at the location where they happen.

The simulator is structured into the following modules:

\begin{itemize}
    \item Simulator
    \item Ontology
    \item World Model
    \item Environment
    \item Planner
\end{itemize}

\subsubsection{Simulator}

The simulator orchestrates the overall simulation loop by coordinating the WorldModel, Environment, and Planner. The Simulator runs the following loop:

\begin{enumerate}
    \item Queries the world model for active events
    \item Lets the environment inject stochastic disturbances into the active events
    \item Asks the planner to propose a list of resource-allocation actions in real-time
    \item Applies the actions proposed by the planner to the world model
    \item Ticks the world model's clock forward deterministically
\end{enumerate}

\subsubsection{Ontology Module}

The ontology module is the core of the simulation, and acts as the ``T-Box'' of the simulator. It implements the event and resource classes of the AISS ontology in Python using Owlready2~\cite{lamy2017owlready}, and provides utilities to query the expected location types of events, expected resources, and transition rules for spawning new events following the termination of old ones.

\subsubsection{World Model}

The world model acts as the deterministic ``A-Box'' of the simulator. It initializes concrete instances of classes from the OWL ontology (aircraft, stands, infrastructure, and initial events), assigns flights to stands, and seeds the simulation with active landing events based on a schedule. 

The world model also initializes a random distance matrix between airport sites, and randomly distributes ground support resources (initial positions) across the environment, to make the task more challenging for the planner.

During execution, the world model maintains and exposes dynamic state such as active events and available sites. It acts as the source of truth for the current state of the world (i.e. the airport).

\subsubsection{Environment}

The environment acts as the stochastic component of the simulation. It injects stochastic disturbances into the environment by injecting delays into active events, and spawning blocking events (i.e. FireEvent) in random locations. It then advances the system by terminating or spawning events according to the world state and the TurnaroundRules, effectively using the world model as the shared semantic state that governs all event transitions.

\subsubsection{Planners}

For the purpose of showcasing the ontology-driven simulation, we have implemented the following two simple planning algorithms:

\begin{itemize}
    \item Greedy Planner,
    \item Beam Search Planner
\end{itemize}

The Greedy Planner makes decisions one event at a time using only the current simulated state. For each event, it determines the required resource types and first checks whether a suitable resource is already available at the target location. If not, it selects the currently available resource of the correct type that is closest to the event location and immediately dispatches it. The planner updates a local simulation of resource locations and availability so that later events see the effects of earlier allocations. Because it never considers future consequences beyond the current event, it is computationally simple and fast, but it may produce suboptimal global allocations when an apparently good local choice creates shortages or longer travel distances for later events.

\begin{figure}[htbp]
    \centering
    \includegraphics[width=\columnwidth]{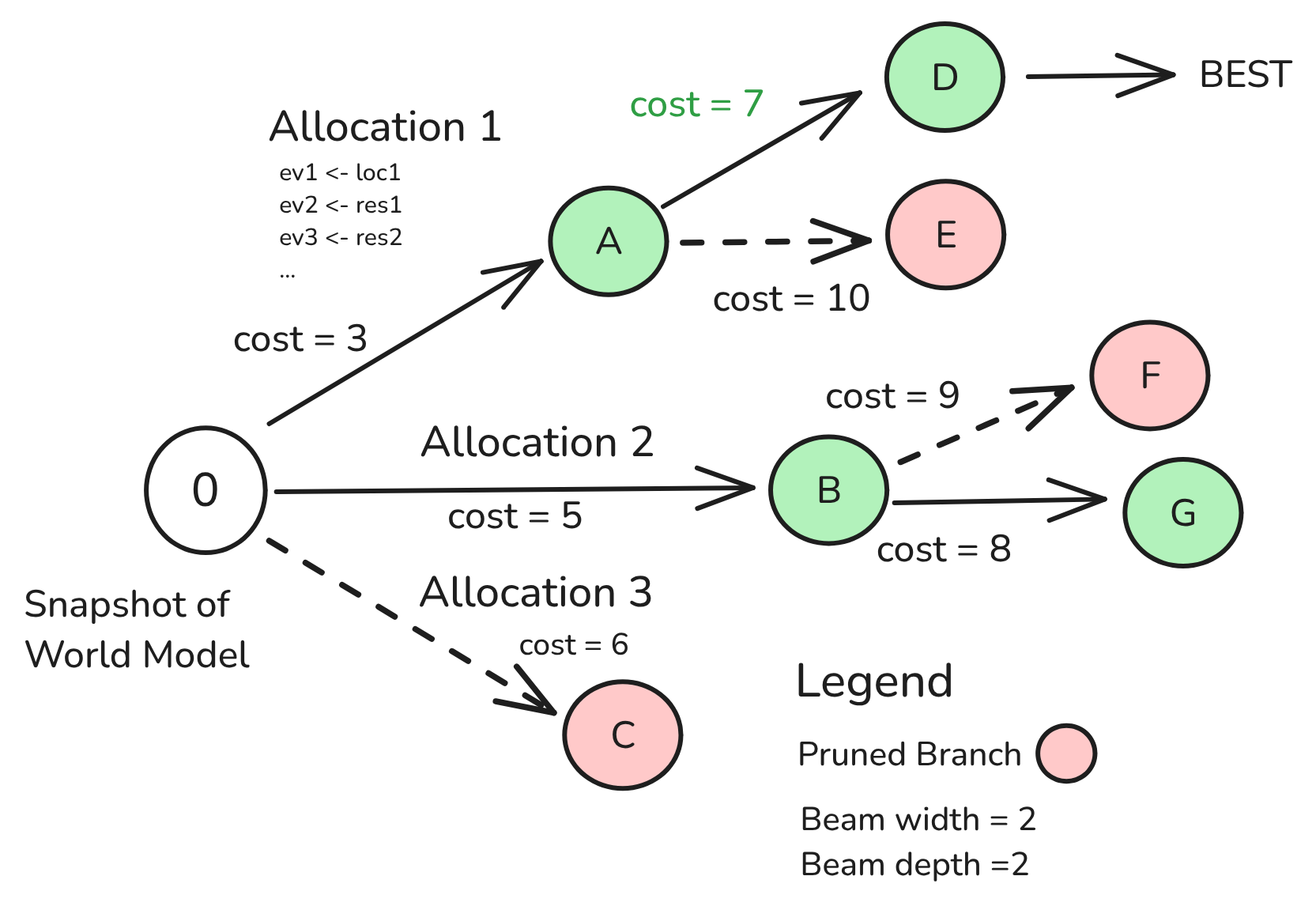}
    \caption{Beam Search.}
    \label{fig:beamSearch}
\end{figure}

The Beam Search Planner, a generalization of the greedy planner, performs a limited look-ahead search over multiple future allocation possibilities. It first determines where each event should occur, then constructs an initial planning state containing resource locations, availability times, and accumulated cost. At each search depth, it simulates resource assignments, updates a hypothetical future world state, and computes a cost based on travel distance. Only the best K candidate states (the beam width) are retained after each expansion, preventing combinatorial explosion. After reaching the configured search depth, it selects the lowest-cost branch and executes only the allocations chosen at the first step of that branch. This gives it a slightly more strategic, future-aware behavior than a purely local allocator. The operation of the Beam Search Planner is exemplified graphically in Figure~\ref{fig:beamSearch}.

\subsection{Experiments}

We use this ontology-driven simulation to test the greedy and the beam search planner against a progressively harsher environment (more delays).

We start the simulation assuming that a certain number of Aircraft are about to land at the simulated airport, and have to undergo turnaround before departing for their next destination.

We take as stop condition for the simulation that all incoming Aircraft be involved in an ``Airborne Outbound Event''.

We use the following metrics to compare the efficiency of the planners:

\begin{itemize}
    \item Time Efficiency,
    \item Success Rate
\end{itemize}

\subsubsection{Time Efficiency}

computed as the average of $E_i$ over the trials, where $E_i$ is the ratio of time left after completing all turnaround tasks to maximum allowed time for completion. It is a measure of how much time margin the planner affords us after completing its tasks, telling us how robust the planner will be under unexpected conditions. The higher the better.

\[
E_i = \left( \frac{T_{\max} - t_i}{T_{\max}} \right) 
\]

\[
\bar{E} = \frac{1}{n}\sum_{i=1}^{n} E_i
\]

\subsubsection{Success Rate}

calculated as the average number of times that the planner completes the task of turnaround on time, i.e. when  completion time (in clock ticks) is below the maximum that was set for the experiment. The higher the better. When the planner fails to terminate under the maximum time, we assume it has failed at its planning task. 

\[
\text{S}(t_i \le T_{\max}) =
\begin{cases}
1 & \text{if } t_i \le T_{\max} \\
0 & \text{otherwise}
\end{cases}
\]

\[
\bar{S} = \frac{1}{n}\sum_{i=1}^{n} \text{S}(t_i \le T_{\max})
\]

We run the experiments with a fixed number of incoming flights (= 3 flights), and a fixed maximum time limit (= 100 clock ticks). We then test each of the two planners against six levels of delay probability: 0\% (events never get delayed), 5\%, 10\%, 20\%, 25\%, and 50\%. The magnitude of the delay that can affect an event ranges from 2 to 5 clock ticks (an undelayed event takes 2 clock ticks). For a total of $2 \times 6 = 12$ configurations. We run 50 trials for each of these configurations, and take the average of the metrics.

\begin{figure}[htbp]
    \centering
    \includegraphics[width=\columnwidth]{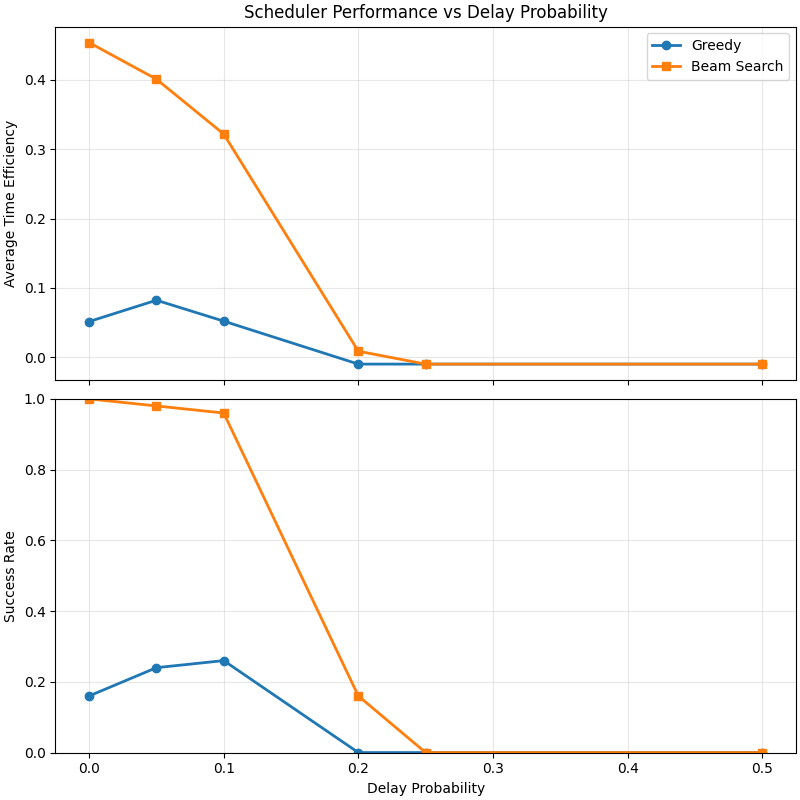}
    \caption{Scheduler performance comparison with increasing delay probability.}
    \label{fig:schedulerComparison}
\end{figure}

Figure~\ref{fig:schedulerComparison} shows the results of these basic experiments. As one can notice, beam search shows superior performance compared to its purely greedy counterpart; both planners experience a sharp decline in performance starting from a delay probability of 20\%.

\revision{Figure~\ref{fig:schedulerComparison} shows that beam search met the deadline in all trials at 0\% injected delay, compared with about 16\% for the greedy planner. At 20\% injected delay, about 16\% of beam search trials and none of the greedy trials met the deadline. At 25\% and 50\%, neither planner met it. The comparison measures the behaviour of the two planners under the same operational model.} The treatment of timeouts in the time efficiency metric is undocumented.

Of course, the two scheduling algorithms that we tested are extremely basic; the goal of this experiment was not to propose a novel scheduling algorithm, but to demonstrate how the AISS ontology can support this kind of modelling, functioning as a base to test/train better schedulers, and thus contribute to future research in improving the allocation of resources in the airport environment.

\subsection{Event Source Tracking}
\label{sec:evtSourceTracking}

\revision{Airport staff and sensors may report on the same turnaround event. AISS uses \texttt{detectedBy} to trace detections to their sources. A report that an event was detected gives different evidence from a report that it finished. We therefore illustrate a separate confirmation policy for determining whether the recorded evidence supports a downstream operation.}

\revision{The example considers a \texttt{StairsPassengerDisembarkEvent} involving a shuttle bus and a stair truck. The policy checks that the main landing gear blocking event and the approach events for the assigned bus and stair truck are confirmed complete for the same aircraft, turnaround, and stand. We represent equipment arrivals using \texttt{GSEApproachEvent}. The resulting \texttt{Ready} status expresses readiness under this illustrative policy.}

\revision{Rules~\ref{rule:humanDetector}--\ref{rule:disembarkReadiness} use SWRL notation~\cite{horrocks2004swrl}. The rules use the published AISS vocabulary\footnote{\url{https://dcalab-unipv.github.io/aiss/ontology.ttl}} and five terms defined for this example. The property \texttt{completionReportedBy} specializes \texttt{detectedBy} for reports of successful completion, and \texttt{CompletionSensor} specializes \texttt{SmartObject} for devices that issue such reports. The properties \texttt{qualifiedFor}, \texttt{independentOf}, and \texttt{inTurnaround} record operator qualification for an event, sensor independence, and the turnaround to which an event belongs, respectively. The snapshot explicitly identifies distinct sensors and distinct event instances where the rules use \texttt{DifferentFrom}.}

\revision{Because \texttt{hasStatus} is functional, the rules are evaluated on a fresh snapshot with current assignments and applicable reports, leaving the statuses being derived unset in that snapshot. The application filters expired reports and recomputes these statuses when the inputs change.}

\begin{figure}
    \centering
    \includegraphics[width=\columnwidth]{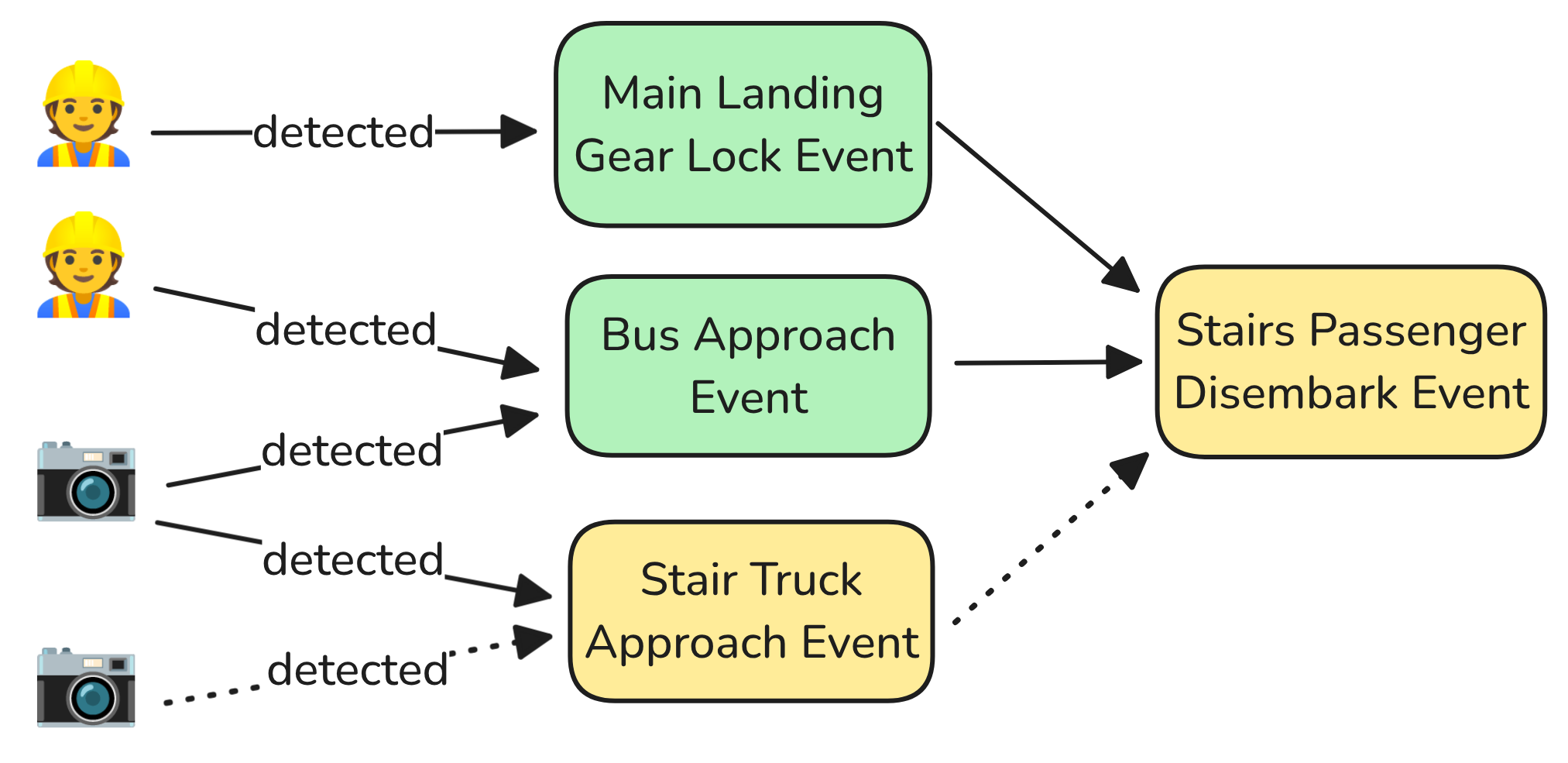}
    \caption{\revision{Completion reports in the two disembarkation scenarios. Arrows labelled ``detected'' represent reports of completion in this example. The dotted path adds the second, independent camera report for the stair truck.}}
    \label{fig:epistemExample}
\end{figure}

\revision{The policy confirms completion when a qualified human operator reports it or when two distinct, independent sensors report it. The expected outcomes are illustrated in Figure~\ref{fig:epistemExample}. With the gear and bus prerequisites already confirmed, a single camera report for the stair truck leaves \texttt{Ready} unentailed. A second report from a distinct, independent camera is sufficient under the stated assumptions. Under open-world semantics, missing evidence leaves readiness unconfirmed. An explicit blocked status requires its own assertion or rule.}

\begin{ruleenv}
\label{rule:humanDetector}
\begingroup\raggedright\small\ttfamily\color{black}
    Event(?e),\newline
    HumanAgent(?h),\newline
    qualifiedFor(?h, ?e),\newline
    completionReportedBy(?e, ?h)\newline
    -> hasStatus(?e, Completed)\par
\endgroup
\end{ruleenv}

\begin{ruleenv}
\label{rule:sensorDetector}
\begingroup\raggedright\small\ttfamily\color{black}
    Event(?e),\newline
    CompletionSensor(?s1),\newline
    CompletionSensor(?s2),\newline
    completionReportedBy(?e, ?s1),\newline
    completionReportedBy(?e, ?s2),\newline
    DifferentFrom(?s1, ?s2),\newline
    independentOf(?s1, ?s2)\newline
    -> hasStatus(?e, Completed)\par
\endgroup
\end{ruleenv}

\begin{ruleenv}
\label{rule:disembarkReadiness}
\begingroup\raggedright\small\ttfamily\color{black}
    StairsPassengerDisembarkEvent(?e),\newline
    Aircraft(?a),\newline
    Bus(?b),\newline
    StairTruck(?s),\newline
    involves(?e, ?a),\newline
    involves(?e, ?b),\newline
    involves(?e, ?s),\newline
    inTurnaround(?e, ?t),\newline
    takesPlaceAt(?e, ?p),\newline
    MainLandingGearBlockEvent(?g),\newline
    prerequires(?e, ?g),\newline
    involves(?g, ?a),\newline
    inTurnaround(?g, ?t),\newline
    takesPlaceAt(?g, ?p),\newline
    hasStatus(?g, Completed),\newline
    GSEApproachEvent(?be),\newline
    involves(?be, ?a),\newline
    involves(?be, ?b),\newline
    inTurnaround(?be, ?t),\newline
    takesPlaceAt(?be, ?p),\newline
    hasStatus(?be, Completed),\newline
    GSEApproachEvent(?se),\newline
    involves(?se, ?a),\newline
    involves(?se, ?s),\newline
    inTurnaround(?se, ?t),\newline
    takesPlaceAt(?se, ?p),\newline
    DifferentFrom(?e, ?be),\newline
    DifferentFrom(?e, ?se),\newline
    DifferentFrom(?be, ?se),\newline
    hasStatus(?se, Completed)\newline
    -> hasStatus(?e, Ready)\par
\endgroup
\end{ruleenv}

\subsubsection{\revision{Comparison of Confirmation Policies}}

\revision{We held the readiness criteria fixed and varied how the stair truck approach was confirmed. The landing gear blocking event and bus approach were already confirmed in all ten synthetic cases. The three variants accepted, respectively, any positive report, positive reports from two distinct sources, or positive reports from a qualified operator or two independent sensors. All variants first restricted reports to the current turnaround.}

\revision{We set whether the truck had actually arrived independently of what the sources reported. Three cases represented an arrival with a qualified operator's report, two independent camera reports, or no reports. In the other seven cases, the truck had not arrived. These cases tested how each policy handled missing, unreliable, or contradictory evidence, including reports carried over from a previous turnaround. We counted a false \texttt{Ready} when the truck had not arrived, and a missed \texttt{Ready} when it had arrived but readiness was unconfirmed.}

\begin{table}[htbp]
\centering
\caption{\revision{Readiness decisions across ten synthetic cases.}}
\label{tab:confirmationComparison}
\small
\color{black}
\begin{tabular}{@{}p{0.44\columnwidth}ccc@{}}
\toprule
\textbf{Policy} & \shortstack{\textbf{Correct}\\\textbf{Ready}} & \shortstack{\textbf{False}\\\textbf{Ready}} & \shortstack{\textbf{Missed}\\\textbf{Ready}} \\
\midrule
Any positive report & 2 & 5 & 1 \\
Two distinct sources & 1 & 2 & 2 \\
Qualification or independence & 2 & 1 & 1 \\
\bottomrule
\end{tabular}
\end{table}

\revision{In these cases, the qualification or independence policy reduced false \texttt{Ready} decisions from five to one while confirming both reported arrivals (Table~\ref{tab:confirmationComparison}). The remaining false decision reveals a limitation of the positive confirmation rules. When two independent cameras report completion, a contradictory operator report does not defeat the positive inference. These counts describe the selected cases and illustrate the effect of the policy assumptions. Rates for operational data would require field observations.}

\section{Limitations \& Future Work}

\revision{Applications that ingest event records can check their completeness with SHACL~\cite{shacl2017}. For example, a shape for an allocation-ready disembarkation record can require explicit links to a stand, a bus, and a stair truck. A separate shape for a completed event can require an end timestamp. These checks complement the OWL axioms and are proposed for integration with operational data.}

Future work will focus on enhancing the coverage of AISS, particularly in areas such as professional roles and equipment. We plan to integrate AISS with other relevant ontologies to support a more comprehensive and unified information model. Additionally, we aim to explore broader use cases for AISS than planning; these use cases could include integration in an airport-wide information system to improve quality of retrieval while ensuring enforcement of correct access control policies.



\section{Conclusion}

\revision{AISS represents turnaround events alongside their dependencies, resource requirements, and detection sources. The competency queries showed how to retrieve these relationships for a specific turnaround. The simulation illustrated how different allocation policies can use the same event and equipment descriptions. A shared representation can help airport partners exchange and interpret information about the same operations. Wider integration could support decision-making across airport systems.}

\revision{The confirmation comparison showed where source information changes a readiness decision. Operator qualification and sensor independence reduced false readiness in the synthetic cases, while contradictory evidence could still produce an incorrect decision. Evaluation with operational records is needed to assess how the model handles the timing, completeness, and reliability of reports across airport systems. Extending the core vocabulary with additional equipment and professional roles would support that evaluation. Longer-term work can investigate information retrieval and access control in a shared airport information system.}

\section*{acknowledgments}
  This work was supported by the MIMIT project ``AVIO (Airport Virtual Infrastructure Operation)'' - Prog n. F/350132/04/X60 - CUP: B19J24001470005.

\end{document}